\documentclass[10pt,twocolumn,letterpaper]{article}

\usepackage[pagenumbers]{cvpr}
\usepackage{tabularx}
\usepackage{booktabs}
\usepackage{amssymb}
\usepackage{subcaption}

\usepackage{multirow}
\usepackage{cuted}
\usepackage{caption}

\definecolor{cvprblue}{rgb}{0.21,0.49,0.74}
\usepackage[pagebackref,breaklinks,colorlinks,allcolors=cvprblue]{hyperref}

\def\confName{CVPR}
\def\confYear{2027}

\title{\textit{InSitu}-Bench: Benchmarking MLLMs for In-Situ Scientific Process Understanding}

\author{
Zipeng Xiao$^{1}$ \qquad Shuquan Ye$^{2}$ \qquad Jiaying Lin$^{3}$ \qquad Hanling Zhang$^{1}$ \\[2pt]
Guanqi Liu$^{4}$ \qquad Shaohui Lin$^{5}$ \qquad Ben Fei$^{1,\dagger}$ \qquad Wanli Ouyang$^{1,6}$ \\[6pt]
$^{1}$CUHK \qquad $^{2}$Shenzhen Loop Area Institute \qquad $^{3}$HKUST \\[2pt]
$^{4}$Nankai University \qquad $^{5}$East China Normal University  \qquad $^{6}$SII
}

\newcommand\blfootnote[1]{%
  \begingroup
  \renewcommand\thefootnote{}\footnote{#1}%
  \addtocounter{footnote}{-1}%
  \endgroup
}

\begin{document}
\maketitle
\blfootnote{$^{\dagger}$Corresponding author (\texttt{benfei@cuhk.edu.hk}).}
\begin{strip}
    \centering
    \includegraphics[width=\textwidth]{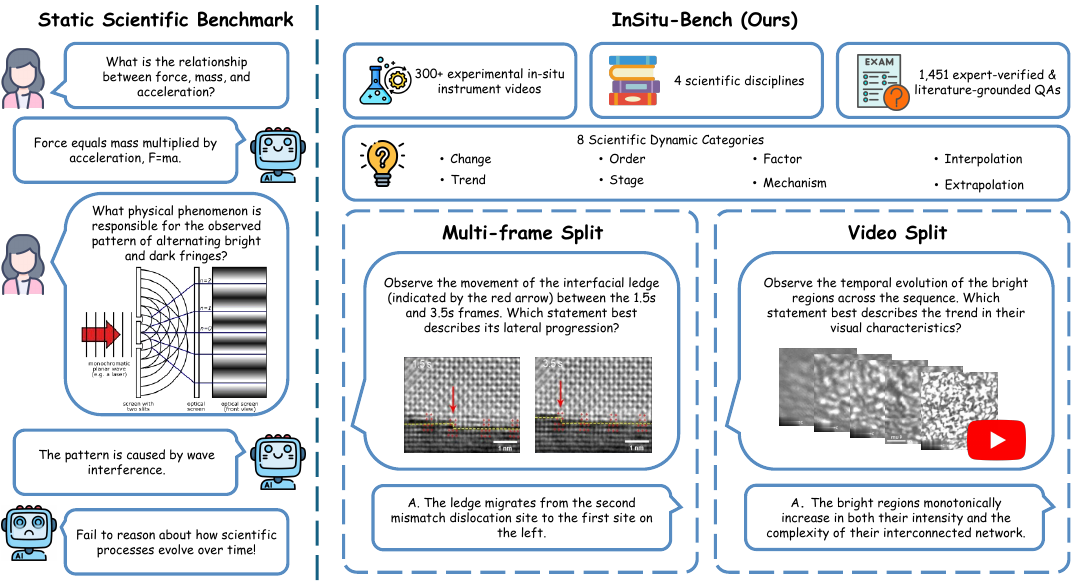}
    \captionof{figure}{Comparison between static scientific benchmarks and InSitu-Bench (Ours). While existing datasets focus on isolated static states, InSitu-Bench benchmarks in-situ scientific process reasoning across 4 disciplines (Physics, Chemistry, Biology, Materials). It features over 200 experimental instrument videos and 1,451 expert-verified QA pairs, uniquely capturing diverse dynamic categories and representation types under Multi-Frame and Video-Clip settings.}
    \label{fig:teaser}
\end{strip}
\begin{abstract}
Scientific understanding often depends on reasoning about how physical, chemical, biological, and material processes evolve over time. 
However, existing benchmarks mainly evaluate general video understanding or static scientific reasoning, leaving dynamic understanding over real-world scientific processes largely underexplored. 
We introduce \textbf{InSitu-Bench}, a dedicated benchmark for \emph{in-situ} scientific process reasoning.
InSitu-Bench contains over 300 real-world experimental videos and 1,451 expert-verified, literature-grounded QA pairs across physics, chemistry, biology, and materials science. 
It covers multiple scientific dynamic categories and representation types, capturing real-world experimental evolution, with two evaluation settings, multi-frame reasoning and video-clip reasoning.
Evaluating 13 state-of-the-art MLLMs, we find that even the best model, Gemini-3.1-Pro, achieves 65.7\% overall accuracy on the multi-frame split and 85.3\% overall accuracy on the video split, below human performance. 
These results suggest that \emph{in-situ} scientific process reasoning remains a major challenge for current multimodal systems.
\end{abstract}

\section{Introduction}
\label{sec:intro}

A central goal of multimodal intelligence is to build systems that can perceive and reason about the physical world across space and time.
Many real-world processes and activities unfold continuously over time rather than through isolated visual states.
For example, understanding activities such as cooking, sports, or social interactions often depends on how events develop, interact, and change over time rather than on a single visual moment.
Similarly, in science, in-situ data records real processes as they evolve, enabling a better understanding of dynamic systems and potentially revealing phenomena that may support new scientific discoveries beyond static data.
As a result, such problems require reasoning over temporal evolution, since important information may not be recoverable from individual frames alone.

Recent multimodal foundation models have demonstrated strong performance across image understanding, temporal understanding, and science-oriented reasoning tasks~\citep{singh2025openai,comanici2025gemini,bai2025qwen3}.
Existing benchmarks have further advanced multimodal evaluation through tasks spanning visual question answering, general video understanding, and scientific reasoning~\citep{liu2024mmbench,li2024mvbench,fu2025video,rein2023gpqa,yue2024mmmu}.
However, most existing benchmarks focus either on event recognition in general videos or interpretation of static scientific observations, largely overlooking the ability to understand scientific processes as evolving systems.
Unlike existing benchmarks that evaluate isolated events or states, our benchmark focuses on temporal evolution, state transitions, and dynamic interactions underlying complex scientific processes.
Such understanding requires models to integrate evidence across time and infer how observed states transform into subsequent process stages.

In scientific domains, many real-world processes are inherently dynamic, including fluid motion, material evolution, and biological activity.
Scientific discoveries often emerge from observing how such systems change over time~\cite{wang2026next,bodakuntla2025situ}.
Transient phenomena, phase transitions, and interaction dynamics can provide critical evidence for uncovering underlying mechanisms, which cannot be fully captured by static or limited observations.
Reasoning about such processes is therefore essential for scientific discovery, experimental analysis, and automated scientific workflows.
This motivates the need for evaluating multimodal models on scientific process reasoning from rich temporal visual evidence in real-world experiments.

To address this gap, we introduce a benchmark built on real-world in-situ experimental recordings.
Here, in-situ refers to directly observing and recording scientific processes during experiments as they evolve, preserving intermediate states and transient dynamics.
These recordings provide a high-fidelity setting for evaluating multimodal temporal reasoning under realistic experimental conditions.
We construct the benchmark from a mix of in-situ experimental videos and contextual descriptions from leading scientific journals, followed by expert selection, adversarial filtering, expert verification, and contamination checks to improve robustness and reduce potential data leakage.

We introduce a dedicated benchmark for in-situ scientific process reasoning.
InSitu-Bench is built upon over 300 real-world in-situ scientific instrument videos spanning four scientific domains, including physics, chemistry, biology, and materials science.
The benchmark contains 1,451 expert-verified and literature-grounded question-answer pairs.
These questions cover diverse fine-grained scientific dynamic categories (\textit{e.g.}, biological dynamics, material transformations, and transport) and scientific representation types (\textit{e.g.}, optical microscopy, electron microscopy, and scanning probe microscopy).
Furthermore, we establish two complementary evaluation settings: multi-frame reasoning and video-clip reasoning.
These two settings require models to reason about scientific processes from either sparse observations or continuous temporal signals.
Through diverse temporal reasoning tasks, our benchmark evaluates whether multimodal models can understand and reason about complex dynamic scientific processes in real-world experimental settings.

We evaluate a broad range of state-of-the-art multimodal large language models, including recent proprietary and open-source models, on InSitu-Bench. Despite their strong capabilities on general-purpose tasks, current models still struggle with in-situ scientific process reasoning.
Under zero-shot evaluation with chain-of-thought prompting where applicable, the best-performing model, Gemini-3.1-Pro, achieves 65.7\% accuracy on the multi-frame split and 85.3\% on the video split, both below the performance of human experts under our evaluation protocol.
The remaining gap is particularly pronounced in tasks requiring models to track temporal changes and infer the evolution of scientific processes from visual observations. 
These findings reveal persistent limitations in current multimodal models' ability to understand dynamic scientific phenomena and establish InSitu-Bench as a challenging testbed for advancing multimodal scientific reasoning.

\begin{table*}[t]
\centering
\small
\setlength{\tabcolsep}{2.5pt}
\renewcommand{\arraystretch}{1.15}

\begin{tabularx}{0.98\textwidth}{@{}l c c >{\raggedright\arraybackslash}X c c c c@{}}
\toprule
\textbf{Benchmark} & \textbf{Domain} & \textbf{Modality} & \textbf{Data Source} & \textbf{\# QA} & \textbf{Format} & \textbf{Temporal} & \textbf{In-situ Seg.} \\
\midrule
MVBench~\citep{li2024mvbench} & General & Video & Existing datasets & 4,000 & MCQ & \checkmark & - \\
LongVideoBench~\citep{wu2024longvideobench} & General & Video & Web videos & 6,678 & MCQ & \checkmark & - \\
Video-MME~\citep{fu2025video} & General & Video & Web videos & 2,700 & MCQ & \checkmark & - \\
MMMU~\citep{yue2024mmmu} & Multi-domain & Image & Exams and textbooks & 11,550 & MCQ / Open & -- & - \\
Video-MMMU & Multi-domain & Video & Educational videos & 900 & MCQ & \checkmark & - \\
MMVU & Multi-domain & Video & Expert videos & 3,000 & MCQ / Open & \checkmark & 155 \\
Video-MMLU & Multi-domain & Video & Lecture videos & 15,746 & Open-ended & \checkmark & 40 \\
SciVideoBench & Scientific & Video & JoVE journal videos & 1,000 & MCQ & \checkmark & 78 \\
\midrule
\textbf{InSitu-Bench} & \textbf{Scientific} & \textbf{Image + Video} & \textbf{In-situ experiments} & \textbf{1,451} & \textbf{MCQ} & \checkmark & \textbf{301} \\
\bottomrule
\end{tabularx}
\vspace{2pt}
\caption{Comparison of existing multimodal benchmarks. \textbf{In-situ Seg.} indicates the number of in-situ process segments. InSitu-Bench distinguishes itself by focusing exclusively on scientific domains, providing a rich testbed with 301 in-situ segments. \textit{JoVE} refers to the Journal of Visualized Experiments.}
\label{tab:benchmark_comparison}
\end{table*}

Our primary contributions are threefold:
\begin{itemize}
\item We construct \textbf{InSitu-Bench}, a dedicated \textit{in-situ} scientific process reasoning benchmark. It includes 1,451 diverse expert-verified and literature-grounded QA pairs across Physics, Chemistry, Biology, and Materials, covering core scientific dynamics and scientific representation types, along with two comprehensive evaluation settings.

\item We construct a predefined catalog of process-oriented reasoning constraints to generate controlled task mixtures for fine-grained diagnosis of model failures in dynamic scientific reasoning.

\item We evaluate 8 proprietary and 5 open-source MLLMs on InSitu-Bench. Our results reveal a human-model gap in scientific temporal reasoning, particularly for fine-grained stage understanding, extrapolation, and mechanism reasoning. Ablations show that larger models and thinking-mode variants generally improve performance, while modality design remains an important direction for future improvement.
\end{itemize}

\section{Related Work}
\label{sec:related}

\subsection{General Temporal Reasoning Benchmarks}

Recent temporal reasoning benchmarks have significantly advanced the evaluation of multimodal models on temporal understanding and reasoning tasks~\citep{li2024mvbench,fu2025video,liu2024tempcompass,wu2024longvideobench}. 
Existing benchmarks evaluate a broad range of capabilities, including motion understanding, event reasoning, temporal localization, long-horizon video comprehension, and egocentric video understanding. 
Benchmarks such as MVBench~\citep{li2024mvbench}, Video-MME~\citep{fu2025video}, and VideoVista~\citep{li2024videovista} provide broad evaluations of video understanding and temporal perception abilities. 
Other benchmarks, including TempCompass~\citep{liu2024tempcompass}, TemporalBench~\citep{cai2024temporalbench}, and TOMATO~\citep{shangguan2025tomato}, focus on fine-grained temporal reasoning, temporal ordering, and temporal dependency understanding. 
LongVideoBench~\citep{wu2024longvideobench}, EgoSchema~\citep{mangalam2023egoschema}, and ReXTime~\citep{chen2024rextime} further extend evaluation toward long-horizon understanding and reasoning across temporally separated events.
Despite these advances, existing benchmarks primarily focus on general-domain activities and everyday visual scenarios. 
In contrast, our benchmark focuses on temporal reasoning over in-situ scientific observations and dynamic scientific processes.

\subsection{Scientific Reasoning Benchmarks}

Recent scientific reasoning benchmarks have substantially advanced the evaluation of multimodal models on expert-level scientific understanding and reasoning~\citep{lu2022learn,rein2023gpqa,yue2024mmmu,yue2025mmmu,ruan2026mme,mukherjee2025mmjee}. 
While these benchmarks primarily focus on static observations, recent efforts have begun to explore scientific understanding in dynamic video scenarios.
SciVid~\citep{hasson2025scivid} introduces a benchmark for evaluating models on diverse domain-specific scientific tasks. 
SciEducator~\citep{xu2026scieducator} focuses on interpreting and explaining scientific videos, while SciVideoBench~\citep{deng2025scivideobench} further advances scientific video reasoning by collecting research-grade experimental videos accompanied by scientific manuscripts and audio narrations.
It evaluates models through conceptual, hypothetical, and quantitative questions, covering experimental procedures, scientific phenomena, and spatiotemporal reasoning. 
Complementing these efforts, InSitu-Bench focuses on in-situ scientific observations captured by experimental instruments, covering diverse characterization techniques and dynamic scientific processes.
It provides a systematic evaluation of multimodal models' ability to interpret experimental observations and reason about the evolution of scientific systems.
\begin{figure*}[t]

    \centering

    \includegraphics[width=\textwidth]{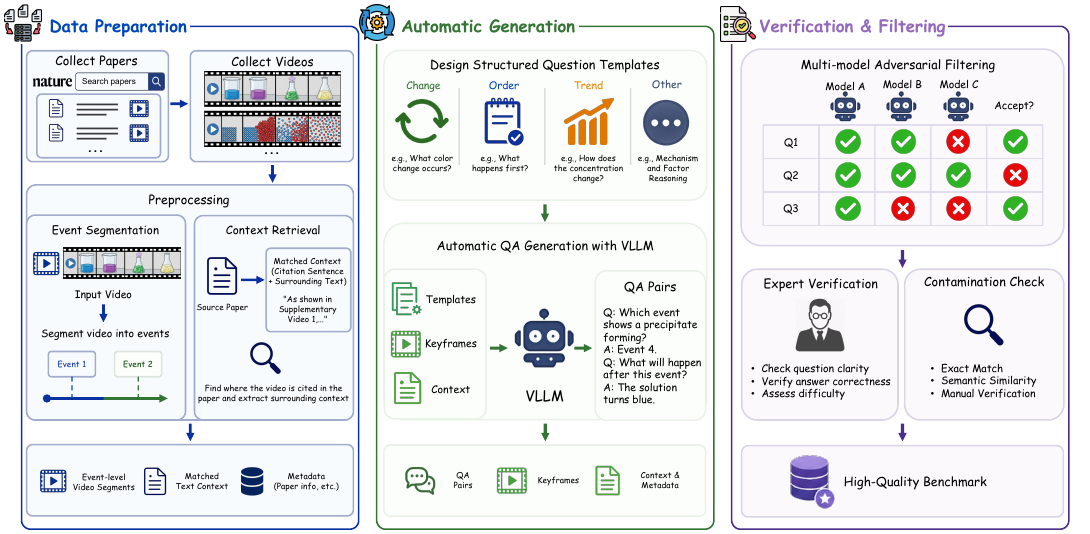}

    \caption{Overview of our benchmark construction pipeline. The pipeline consists of three stages: (1) Data Collection and Preprocessing, where scientific papers and associated videos are collected, aligned through video-citing contexts, and segmented into event-level clips; (2) Template Design and Automatic Generation, where structured task prompts guide a vision-language model to generate question–answer pairs from keyframes, video clips, and associated textual contexts; and (3) Verification and Filtering, where candidate QA pairs undergo multi-model adversarial filtering, followed by expert review and contamination checks to ensure benchmark quality.}

    \label{fig:pipeline}

\end{figure*}

\section{Benchmark}
\label{sec:benchmark}
\subsection{Task Construction}
\label{sec:task}

\begin{figure*}[t]
    \centering
    \includegraphics[width=\textwidth]{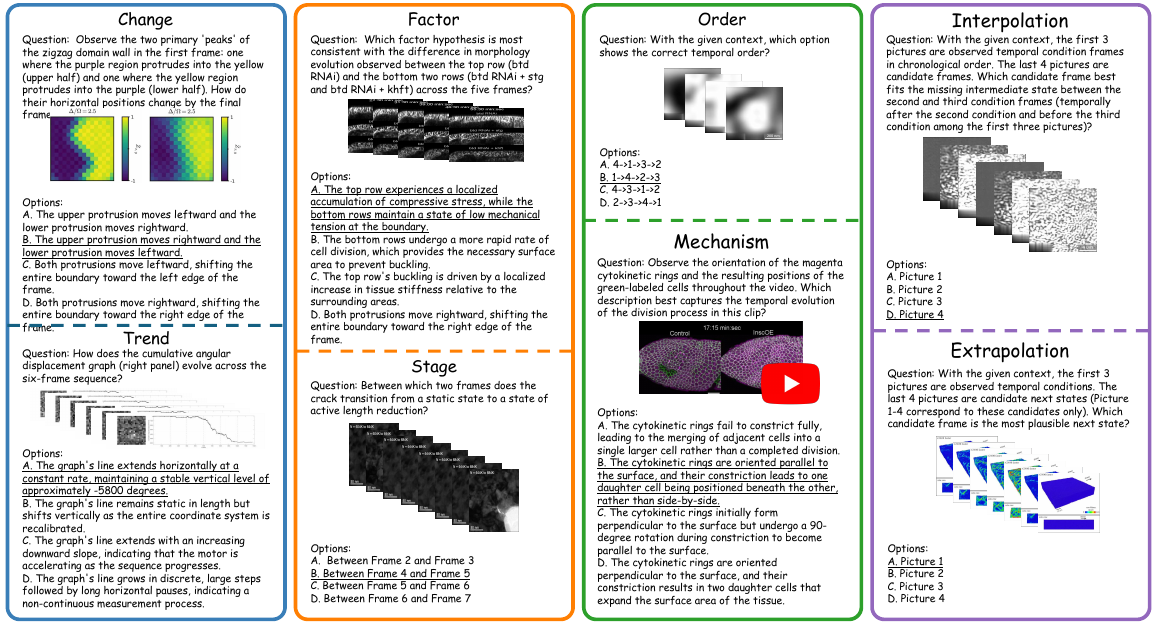}
    \caption{Representative examples from InSitu-Bench across different scientific domains. Solving these questions requires understanding temporal evolution in scientific processes, involving both domain-specific knowledge and multi-frame reasoning.}
    \label{fig:samples}
\end{figure*}

We design our benchmark based on real-world scientific observation workflows, where researchers analyze evolving physical systems through sequential experimental evidence.
In such settings, understanding a process requires identifying how observable phenomena change over time, how different phases of a process are organized, and what underlying factors drive the observed evolution.
Motivated by this, we define a set of tasks that correspond to key reasoning requirements in scientific analysis of dynamic systems.
Examples of benchmark questions are shown in Figure~\ref{fig:samples}.

\paragraph{Temporal perception.}
This category evaluates the ability to track observable changes in scientific processes.
The \textit{change} task focuses on identifying what physical or structural properties differ across time, while the \textit{trend} task evaluates whether models can capture the overall direction or pattern of evolution in observed variables.

\paragraph{Temporal structure understanding.}
Scientific experiments often proceed through multiple phases with distinct behaviors. The \textit{stage identification} task evaluates whether models can distinguish different phases of a process, while the \textit{order reasoning} task tests whether models can recover the correct temporal ordering of observations.

\paragraph{Temporal inference.}
In real scientific analysis, not all intermediate states of a process are directly observed or explicitly recorded. 
The \textit{interpolation} task evaluates whether models can infer missing intermediate states, while the \textit{extrapolation} task tests whether models can predict plausible future evolution of the system.

\paragraph{Scientific process reasoning.}
Beyond surface-level dynamics, scientific understanding requires reasoning about latent causes of observed behavior.
The \textit{factor} task evaluates whether models can infer underlying conditions influencing the process, while the \textit{mechanism} task evaluates whether models can explain the physical process governing the observed evolution.

To reflect realistic scientific data acquisition, we consider two observation regimes.
The multi-frame setting simulates discrete experimental snapshots collected at sparse time points, while the video setting provides continuous temporal recordings of the exact same underlying process.
Overall, these tasks reflect reasoning requirements in real scientific workflows, spanning the full spectrum from perceptual tracking of changes to high-level inference of mechanisms driving physical systems.

\subsection{Data Curation}

We construct the benchmark through a three-stage pipeline that transforms in-situ scientific recordings into structured temporal reasoning tasks.
The pipeline is designed to ensure broad coverage of scientific processes while maintaining high-quality evaluation samples.

\paragraph{Data Collection and Preprocessing.}
We collect scientific papers and their associated in-situ experimental videos from multiple scientific domains, including physics, chemistry, biology, and materials science.
To associate visual observations with scientific context, we extract video-citing passages from source papers and align them with the corresponding videos.
After manual filtering by two human experts with natural science backgrounds, 301 high-quality videos are retained, covering diverse scientific experimental processes.
We further employ Qwen3-VL-Plus to segment videos into coherent scientific events based on semantic and visual transitions, enabling finer-grained question generation while removing uninformative segments.

\paragraph{Task Prompting and Automatic Generation.}
Following our task design, we use task-specific prompts with Gemini-3-Flash to generate multiple-choice question--answer pairs from scientific observations.
The model takes either sampled keyframes or short video clips together with associated textual context as input.
Different prompts are designed for different task categories to encourage generation of questions that cannot be answered from textual context alone, but instead require reasoning over visual temporal dynamics.
This process enables scalable generation of diverse temporal reasoning questions across scientific processes.

\paragraph{Verification and Filtering.}
We perform a multi-stage verification pipeline to improve benchmark quality and reliability.
We first use GPT-5-mini and Gemini-3-Flash to identify text leakage by testing whether questions can be answered from textual context alone. 
Questions that can be answered without visual evidence are removed. We further apply adversarial filtering with GPT-5-mini, Gemini-3-Flash, and Qwen3-VL-Plus to remove overly simple questions.
Specifically, questions consistently answered correctly by these models are discarded. The remaining samples are independently reviewed by two human experts for scientific correctness, visual evidence support, answer validity, and ambiguity.
We further conduct contamination checks to identify potential overlaps with existing data and publicly available sources.
After the full verification pipeline, the resulting dataset contains 1,234 multi-frame samples and a strictly filtered video subset of 217 samples. Detailed filtering criteria and statistics are provided in Sec. 6 of the supplementary material.

\begin{figure*}[t]
    \centering
    \begin{subfigure}[t]{0.32\textwidth}
        \centering
        \includegraphics[width=\linewidth]{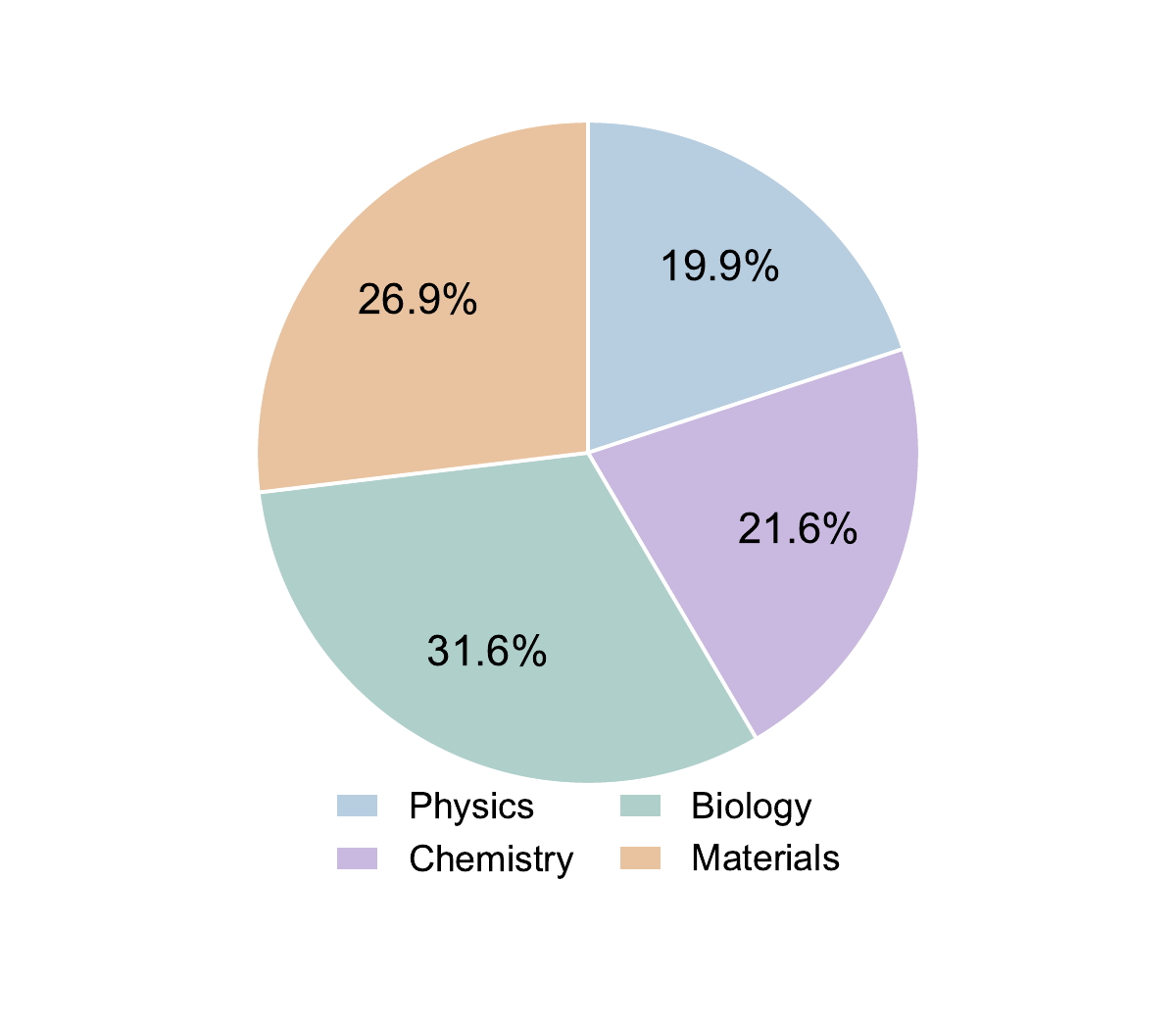}
        \caption{}
        \label{fig:domain_distribution}
    \end{subfigure}
    \hfill
    \begin{subfigure}[t]{0.32\textwidth}
        \centering
        \includegraphics[width=\linewidth]{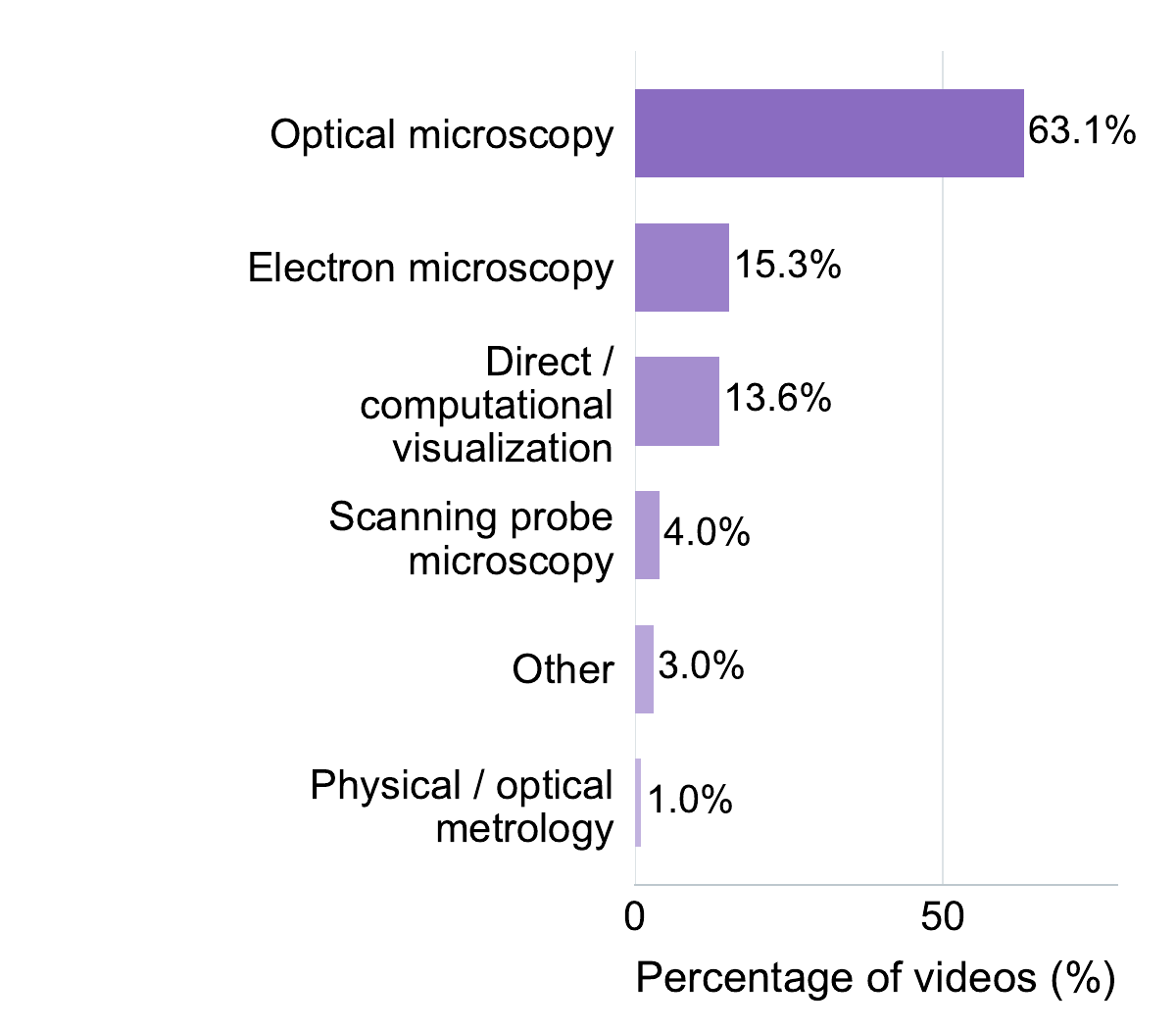}
        \caption{}
        \label{fig:characterization_distribution}
    \end{subfigure}
    \hfill
    \begin{subfigure}[t]{0.32\textwidth}
        \centering
        \includegraphics[width=\linewidth]{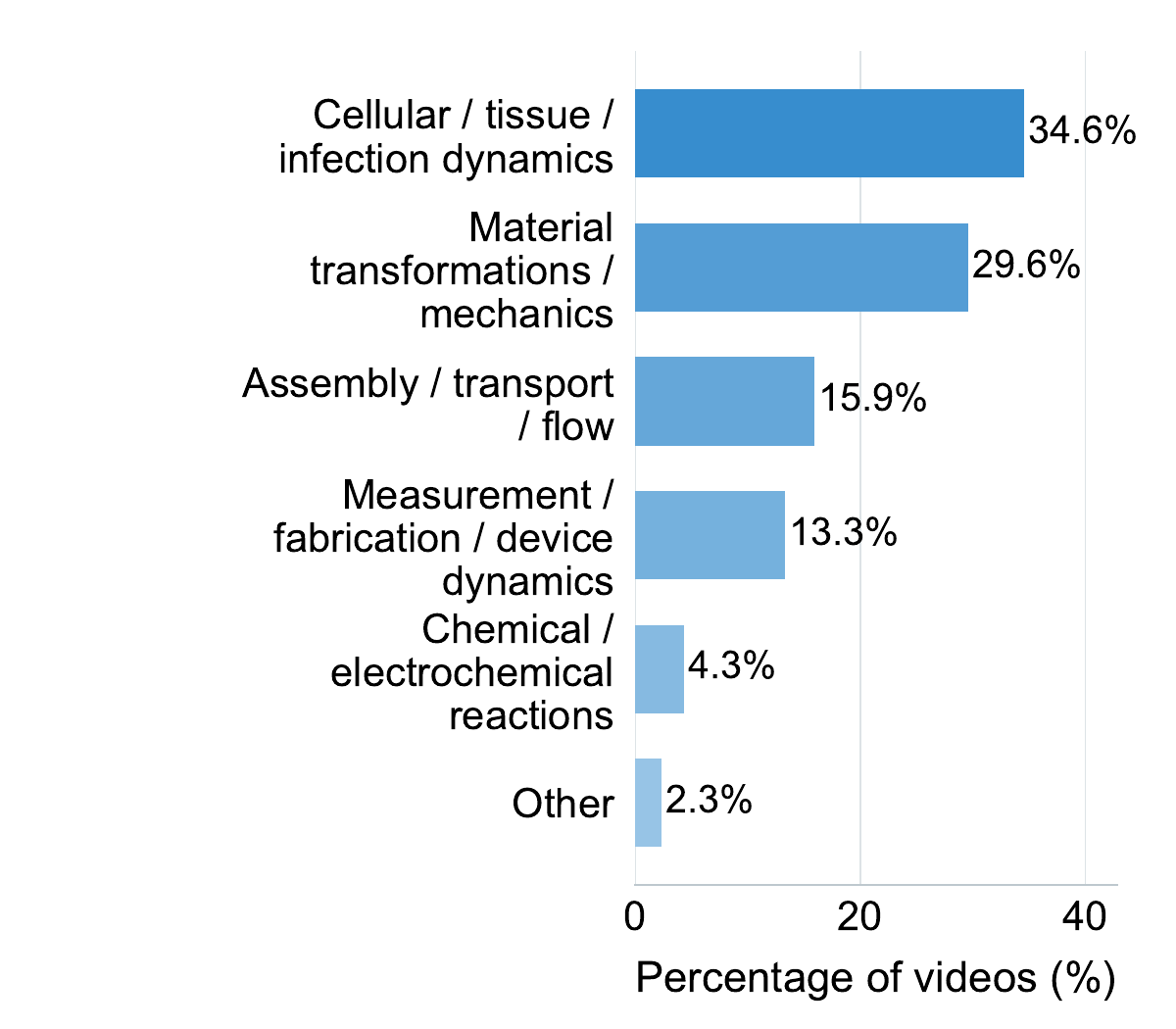}
        \caption{}
        \label{fig:process_distribution}
    \end{subfigure}
    \caption{
        Scientific coverage of InSitu-Bench at the video level.
        We characterize the videos from three complementary perspectives:
        (a) scientific domains, (b) representation types, and
        (c) dynamic processes captured in the experiments.
    }
    \label{fig:overview}
\end{figure*}

\subsection{Data Analysis}
To further characterize our benchmark, we summarize its key properties in Figure~\ref{fig:overview}.
Figure~\ref{fig:overview}(a) shows the disciplinary distribution of in-situ data, covering physics, biology, chemistry, and materials science, with a relatively balanced representation across the four disciplines.
Figure~\ref{fig:overview}(b) illustrates the variety of visual representations in our benchmark, ranging from fine-grained microscopic images to numerical and scientific visualizations, including fluorescence microscopy, electron microscopy, numerical simulations, and macroscopic experimental recordings. 
These representations span multiple spatial scales and capture diverse patterns of temporal evolution, providing a testbed for evaluating whether models can reason across different observational modalities and scientific contexts.
Figure~\ref{fig:overview}(c) shows the broad range of dynamic processes captured in our benchmark, including cellular and tissue dynamics, material transformations, assembly and transport, and chemical or electrochemical reactions.
QA examples in Figure~\ref{fig:samples} provide a closer look at the diverse in-situ data and scientific phenomena represented in our benchmark.

Table~\ref{tab:benchmark_comparison} compares our benchmark with existing scientific reasoning and video understanding benchmarks.
Although benchmarks such as MMVU and SciVideoBench include scientific and research-related content, their coverage of in-situ experimental data remains relatively limited.
Understanding in-situ experiments is essential for scientific discovery, as it allows researchers to directly observe how materials and physical or chemical systems evolve under controlled conditions, identify critical transitions and intermediate states, and gain insights into the underlying mechanisms of scientific phenomena.
Unlike existing benchmarks that cover broader scientific content, InSitu-Bench specifically focuses on understanding in-situ experimental data.
It provides substantially broader coverage of in-situ data, including more samples, a wider range of experimental representations, and more diverse categories of scientific dynamics.
These characteristics enable a more systematic evaluation of multimodal models' capabilities in understanding dynamic scientific processes.
We provide representative cases in Supplementary Material, Sec.~7, showcasing diverse types of previously unexplored in-situ data that are not covered by existing benchmarks.

\section{Experiments}

\subsection{Experimental Setup}
\paragraph{Baselines.}
We evaluate a diverse set of multimodal large language models (MLLMs), covering both proprietary and open-source systems to ensure a comprehensive assessment of current capabilities in scientific process reasoning.
Specifically, we evaluate the Google Gemini-3 series (Gemini-3.1-Flash-Lite, Gemini-3.1-Flash-Lite-Thinking, and Gemini-3.1-Pro)~\citep{gemini3.1flash-lite,gemini3.1pro}, OpenAI GPT-5 series (GPT-5 and GPT-5-Mini)~\citep{gpt5report}, and Anthropic Claude-4.5 series (Claude-Haiku-4.5, Claude-Sonnet-4.5, and Claude-Haiku-4.5-Thinking)~\citep{haiku45report,sonnet45report}.
These models span different scales and reasoning configurations, allowing us to analyze both base capability and the effect of reasoning-enhanced variants.
For open-source models, we evaluate the Qwen3-VL series (Qwen3-VL-8B-Instruct, Qwen3-VL-32B-Instruct, and Qwen3-VL-32B-Thinking)~\citep{bai2025qwen3} and InternVL3.5 (InternVL3.5-8B and InternVL3.5-14B), covering different model scales and inference strategies.

We further conduct human evaluation with three senior graduate students.
All three participants independently evaluate the same subset of 60 questions from the multi-frame split and 30 questions from the video-clip split.
We report the average scores across the three evaluators.
Additional details of the human evaluation protocol are provided in Supplementary Material, Sec.~8.
Human evaluation serves as an additional reference for assessing the difficulty of our benchmark and contextualizing model performance against human-level understanding.

\begin{table*}[t]
\centering
\footnotesize
\setlength{\tabcolsep}{3.5pt}

\begin{tabular}{l | cccccccc | cccc}
\toprule

\multirow{2}{*}{\textbf{Model}} & \multicolumn{8}{c|}{Multi-frame} & \multicolumn{4}{c}{Video} \\
{} & Change & Extrap. & Fact. & Interp. & Order & Stage & Trend & \textbf{All} 
& Fact. & Mech. & Trend & \textbf{All} \\
\midrule

Random Choice & 29.2 & 25.0 & 27.8 & 25.6 & 23.1 & 24.5 & 25.0 & 25.0 & 19.9 & 17.7 & 22.8 & 23.7  \\
Human         & - & - & - & - & - & - & - & 74.9 & - & - & - & 91.1  \\

\midrule

\multicolumn{13}{c}{\rule{0pt}{0.5ex}\textbf{Proprietary Models}}\\
\cmidrule(lr){1-13}

Gemini-3.1-Pro~\citep{gemini3.1pro}
& \textbf{88.9} & \underline{61.8} & \underline{67.7} & \textbf{66.2} & \textbf{64.6} & 64.1 & \textbf{87.5} & \textbf{65.7}
& \textbf{81.9} & \textbf{89.5} & \textbf{79.3} & \textbf{85.3} \\

Gemini-3.1-Flash-Lite-Thinking~\citep{gemini3.1flash-lite}
& 77.8 & 40.4 & \textbf{74.2} & 41.0 & 44.4 & 16.9 & 45.8 & 41.4
& 63.9 & 59.0 & \underline{65.5} & 61.8 \\

Gemini-3.1-Flash-Lite~\citep{gemini3.1flash-lite}
& 66.7 & 39.7 & 54.8 & 35.3 & 45.7 & 59.0 & \underline{70.8} & 41.7
 & 55.4 & 61.0 & 44.8 & 56.7 \\

GPT-5~\citep{gpt5report}
& 70.4 & 56.9 & 58.1 & \underline{65.3} & \underline{55.9} & 64.1 & 66.7 & \underline{61.4}
& \underline{66.3} & \underline{73.3} & 41.4 & \underline{66.4} \\

GPT-5-Mini~\citep{gpt5report}
& 55.6 & 46.8 & 51.6 & 55.0 & 50.4 & \underline{73.1} & 62.5 & 53.5
 & 60.2 & 62.9 & 24.1 & 56.7 \\

Claude-4.5-Sonnet~\citep{sonnet45report}
& \underline{81.5} & 37.8 & 61.3 & 48.6 & 32.0 & 55.1 & 41.7 & 44.1
& 56.6 & 69.5 & 31.0 & 59.4 \\

Claude-4.5-Haiku-Thinking~\citep{haiku45report}
& 44.4 & 40.4 & 61.3 & 41.8 & 43.7 & 46.2 & 58.3 & 43.0
& 63.9 & 72.4 & 41.4 & 65.0 \\

Claude-4.5-Haiku~\citep{haiku45report}
& 63.0 & 27.7 & 45.2 & 35.8 & 27.6 & 61.5 & 54.2 & 35.2
& 65.1 & \underline{73.3} & 27.6 & 64.1 \\

\midrule

\multicolumn{13}{c}{\rule{0pt}{0.5ex}\textbf{Open-source Models}}\\
\cmidrule(lr){1-13}

Qwen3-VL-32B-Thinking~\citep{bai2025qwen3}
& 66.7 & 44.6 & 38.7 & 45.0 & 45.1 & \textbf{76.9} & 54.2 & 47.3
& 63.9 & 51.4 & 55.2 & 56.7 \\

Qwen3-VL-32B-Instruct~\citep{bai2025qwen3}
& 33.3 & 24.3 & 29.0 & 30.2 & 21.3 & 70.5 & 45.8 & 30.0
& 55.4 & 56.2 & 37.9 & 53.5 \\

Qwen3-VL-8B-Instruct~\citep{bai2025qwen3}
& 29.6 & 22.8 & 12.9 & 22.8 & 22.8 & 57.7 & 25.0 & 25.0
 & 31.3 & 33.3 & 37.9 & 33.2 \\

InternVL3.5-14B~\citep{wang2025internvl3} & 48.1 & 22.8 & 51.6 & 26.2 & 29.1 & 69.2 & 41.7 & 30.2  & 51.8 & 41.0 & 13.8 & 41.5 \\

InternVL3.5-8B~\citep{wang2025internvl3} & 51.9 & 28.5 & 54.8 & 27.5 & 30.7 & 69.2 & 62.5 & 32.9 & 32.5 & 23.8 & 17.2 & 26.3 \\

\bottomrule
\end{tabular}

\caption{
Benchmark performance of closed-source and open-source MLLMs on our benchmark. The benchmark evaluates process-centric scientific understanding from raw observations. All results are reported in accuracy (\%), where higher values indicate better performance. Video tasks include Fact., Mech., and Trend. Multi-frame tasks include Change, Extrap., Fact., Interp., Order, Stage, and Trend. ``All'' denotes overall accuracy across tasks. Best and second-best results are highlighted in \textbf{bold} and \underline{underlined}, respectively. Here, Fact. denotes factor reasoning, Mech. denotes mechanistic reasoning, Extrap. denotes extrapolation, and Interp. denotes interpolation.
}
\label{tab:main_results}
\end{table*}

\paragraph{Implementation details.}

We evaluate all models under a zero-shot setting without any fine-tuning or few-shot demonstrations.
A unified, task-agnostic prompt is shared across all models to ensure fair comparison, and all results are reported in terms of multiple-choice accuracy.
The prompt provides consistent task instructions while preserving the original question content and answer choices.
Following common practice in existing video benchmarks~\citep{fu2025video,wu2024longvideobench,fu2026video}, we uniformly sample 32 frames from each video to standardize the input format.
The sampled frames are then formatted as multi-frame or video-clip inputs depending on the model interface.
We maintain consistent visual inputs across models whenever supported by their respective interfaces.
For both splits, we use greedy decoding with temperature set to 0 and report the results from a single evaluation run for each model.
We apply a consistent answer extraction and evaluation protocol across all models, with exact answer matching used to calculate accuracy.

\subsection{Main Results}

\paragraph{Challenging Temporal Reasoning Benchmark.}
As shown in Table~\ref{tab:main_results}, current MLLMs still fall short of human performance across both splits, indicating that understanding dynamic scientific processes remains challenging.
Human evaluators achieve 74.9\% and 91.1\% overall accuracy on the multi-frame and video splits, respectively, compared with 65.7\% and 85.3\% achieved by the best-performing model, Gemini-3.1-Pro.
Although the performance gap varies across the two splits, current models have not yet matched human performance.
These results highlight the remaining challenges in interpreting evolving scientific observations and reasoning about dynamic processes.

\paragraph{Proprietary Models Lead Overall Performance.}
Proprietary models generally outperform open-source models in terms of overall accuracy across both splits.
Gemini-3.1-Pro achieves the highest overall accuracy on both the multi-frame split (65.7\%) and the video split (85.3\%), outperforming the strongest open-source model, Qwen3-VL-32B-Thinking, which achieves 47.3\% and 56.7\%, respectively.
The performance gap is 18.4 percentage points on the multi-frame split and 28.6 percentage points on the video split.
Gemini-3.1-Pro also achieves the highest accuracy across all three video task categories, including factual reasoning (81.9\%), mechanistic reasoning (89.5\%), and trend reasoning (79.3\%).
These results demonstrate the strong performance of proprietary models on scientific process understanding, while also revealing substantial room for improvement in open-source models.

\begin{figure*}[t]
\centering
\begin{minipage}[b]{0.49\linewidth}
    \centering
    \includegraphics[width=\linewidth]{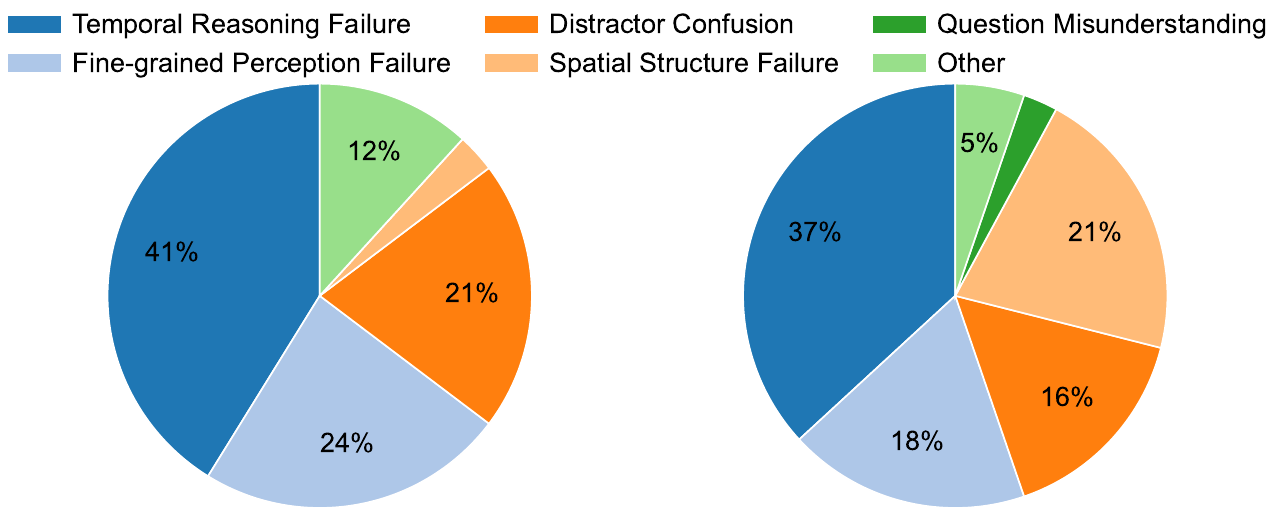}
    \label{fig:fig1}
\end{minipage}
\hfill
\begin{minipage}[b]{0.49\linewidth}
    \centering
    \includegraphics[width=\linewidth]{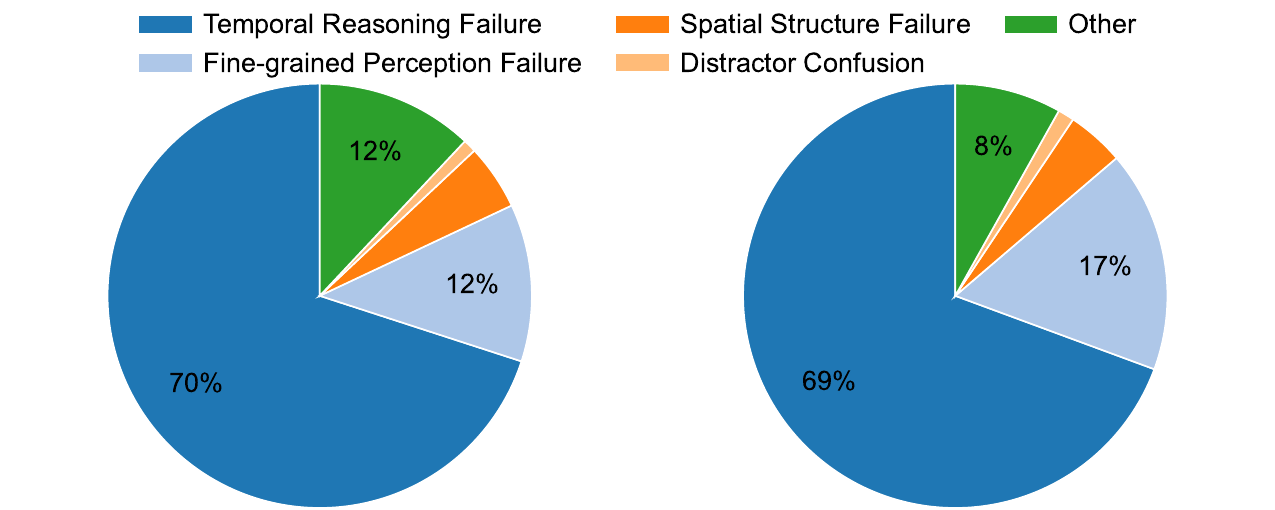}
    \label{fig:fig2}
\end{minipage}
\caption{
Error decomposition under perception and reasoning tasks. 
From left to right: Gemini-3.1-Pro (perception), Qwen3-VL-32B-Thinking (perception), Gemini-3.1-Pro (reasoning), and Qwen3-VL-32B-Thinking (reasoning).
}
\label{fig:two_figs}
\end{figure*}

\begin{figure}[h]
    \centering
    \includegraphics[width=\columnwidth]{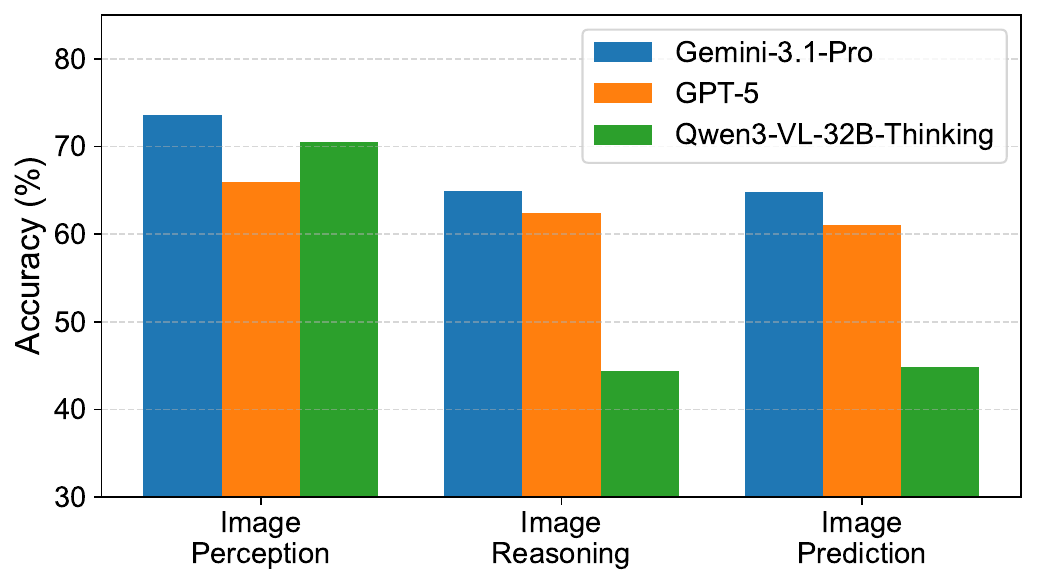}
    \caption{
    Comparison of accuracy in temporal perception, reasoning, and prediction tasks across humans and selected representative MLLMs. 
}
    \label{fig:capability}
\end{figure}

\paragraph{Scaling and Thinking Improve Performance.}
Larger models generally achieve better performance across the evaluated model families, although the gains vary across tasks and modalities.
For example, GPT-5 outperforms GPT-5-Mini on both the multi-frame split (61.4\% vs. 53.5\%) and the video split (66.4\% vs. 56.7\%).
Similarly, Qwen3-VL-32B-Instruct outperforms Qwen3-VL-8B-Instruct on both splits, particularly on the video split (53.5\% vs. 33.2\%).
Reasoning-oriented variants also show improvements in some settings.
For instance, Qwen3-VL-32B-Thinking outperforms its Instruct counterpart on both splits, while Claude-4.5-Haiku-Thinking achieves higher accuracy than Claude-4.5-Haiku on both splits.
The benefits of model scaling and explicit reasoning vary across model families and evaluation settings, suggesting that their effects on scientific process understanding are not uniform.

\subsection{Experiment Analysis}

We group multi-frame tasks into three capability categories based on their temporal reasoning requirements: perception-oriented tasks (Change, Stage, and Trend), reasoning-oriented tasks (Factor and Order), and prediction-oriented tasks (Interpolation and Extrapolation).
As shown in Figure~\ref{fig:capability}, model performance varies across categories, revealing a gap between visual perception and higher-level temporal reasoning.
Gemini-3.1-Pro achieves the strongest performance, with accuracy decreasing from 73.6\% on perception to 64.9\% on reasoning and 64.8\% on prediction.
GPT-5 shows a similar but less pronounced pattern, achieving 65.9\%, 62.4\%, and 61.0\%, respectively.
In contrast, Qwen3-VL-32B-Thinking exhibits a larger gap, with accuracy dropping from 70.5\% on perception to 44.5\% on reasoning and 44.8\% on prediction.
These results suggest that recognizing visual changes does not necessarily translate into effective temporal inference and prediction.

This performance gap varies across models: Gemini-3.1-Pro and GPT-5 show relatively stable performance across the three categories, while Qwen3-VL-32B-Thinking exhibits a more substantial decline in reasoning and prediction tasks.
These results further suggest that strong visual understanding alone may not be sufficient for effective temporal reasoning, highlighting the value of evaluating different temporal capabilities separately rather than relying solely on aggregate accuracy.

\subsection{Error Analysis}

We present the error decomposition results in Figure~\ref{fig:two_figs}, showing error distributions across perception and reasoning tasks for both models. 
All incorrect predictions are manually inspected and assigned to a primary error type using Gemini-3.1-Pro as the annotator.

In perception tasks, errors are relatively balanced across categories, suggesting that failures mainly arise from visual ambiguity rather than systematic reasoning limitations. 
Gemini-3.1-Pro exhibits 41\% temporal errors, followed by fine-grained perception (24\%) and distractor confusion (21\%). 
Qwen3-VL-32B-Thinking shows a similar trend but with more spatial errors (21\% vs. 3\%), indicating differences in spatial sensitivity.

In contrast, reasoning tasks show a strong concentration of temporal errors, accounting for 70\% and 69\% for Gemini and Qwen, respectively. 
The increase from perception to reasoning (41\% → 70\% for Gemini and 37\% → 70\% for Qwen) suggests that current MLLMs struggle with maintaining temporal consistency during complex reasoning chains rather than basic visual recognition. 
Despite minor differences between models, both exhibit similar temporal reasoning limitations, highlighting the challenge of modeling evolving scientific processes.

\section{Conclusion}
We introduce \textbf{InSitu-Bench}, the first benchmark for in situ scientific process reasoning.
Built upon over 300 in situ experimental recordings and 1,451 expert-verified question-answer pairs, InSitu-Bench evaluates temporal reasoning over dynamic scientific processes across physics, chemistry, biology, and materials science under both multi-frame and video settings.
Evaluation of state-of-the-art MLLMs reveals a substantial gap from human experts: while models perform well on perception-oriented tasks, they remain limited in higher-level temporal reasoning, mechanism understanding, and future process prediction.

{
    \small
    \bibliographystyle{ieeenat_fullname}
    \bibliography{main}
}

\clearpage
\setcounter{page}{1}
\maketitlesupplementary

\section*{LLM Usage Statement}

We used GPT-5, Gemini-3-Flash, Qwen3-VL-Plus, and other LLMs to assist with benchmark construction, including question generation, annotation, text leakage checking, and question filtering.
The generated and filtered questions were subsequently reviewed and verified by
human experts.
We also used ChatGPT to assist with language polishing of the manuscript.
The authors take full responsibility for the content of this paper.

\section{Verification and Filtering}
We apply automated checks and expert review to improve question quality.
All model inference was performed with a temperature of 0.7.
First, GPT-5-mini and Gemini-3-Flash receive the question and options without visual input, with three attempts per model.
We remove questions if either model answers all three attempts correctly or if the models answer correctly in at least four of six attempts. We then test the remaining candidates with visual input using GPT-5-mini, Gemini-3-Flash, and Qwen3-VL-Plus, with three attempts per model. Questions answered correctly in all nine attempts are considered overly simple and excluded.
Two human experts independently review retained questions for scientific correctness, visual evidence support, answer validity, and ambiguity.

Table~\ref{tab:filter-family-summary} summarizes model-level differences by family group, and Table~\ref{tab:filter-family-models} lists each model's overall accuracy and \(\Delta_{\mathrm{acc}}\), the accuracy on filter-correct questions minus that on filter-incorrect questions. 
Across all three filters, the same-family group has a higher mean \(\Delta_{\mathrm{acc}}\) (Qwen3-VL-Plus: +14.41 vs. $-5.65$ pp; Gemini-3-Flash: +34.12 vs. +13.99 pp; GPT-5 mini: +37.50 vs. +14.48 pp).
This pattern suggests that same-family models perform relatively better on questions their filter answers correctly, indicating an association between family overlap and filter sensitivity.

\begin{table*}[t]
\centering
\tiny
\setlength{\tabcolsep}{4.2pt}
\renewcommand{\arraystretch}{1.12}
\resizebox{\textwidth}{!}{%
\begin{tabular}{llrrrr}
\hline
\textbf{Filter} & \textbf{Family group} & \textbf{Models} &
\textbf{Mean $\Delta_{\mathrm{acc}}$ (pp)} &
\textbf{Median (pp)} & \textbf{SD (pp)} \\
\hline
Qwen3-VL-Plus & Same family & 3 & +14.41 & +24.65 & 21.09 \\
Qwen3-VL-Plus & Other families & 8 & -5.65 & -5.33 & 5.85 \\
Gemini-3-Flash & Same family & 3 & +34.12 & +40.45 & 11.38 \\
Gemini-3-Flash & Other families & 8 & +13.99 & +19.02 & 12.83 \\
GPT-5 mini & Same family & 2 & +37.50 & +37.50 & 9.63 \\
GPT-5 mini & Other families & 9 & +14.48 & +19.17 & 9.01 \\
\hline
\end{tabular}%
}
\caption{Filter-family comparison on a common question set per filter.
\(\Delta_{\mathrm{acc}}\) is accuracy on filter-correct questions minus
accuracy on filter-incorrect questions. Mean, median, and standard deviation
(SD) are computed across models with equal model weights.}
\label{tab:filter-family-summary}
\end{table*}

\begin{table*}[t]
\centering
\setlength{\tabcolsep}{4.1pt}
\renewcommand{\arraystretch}{1.04}
\begin{tabular}{llrrr}
\hline
\textbf{Final model} & \textbf{Family} & \textbf{Overall acc. (\%)} &
\textbf{$\Delta_{\mathrm{acc}}$ (pp)} \\
\hline
\multicolumn{4}{l}{\textit{Qwen3-VL-Plus filter}} \\
Qwen3-VL-32B-Instruct & Same & 30.0 & +24.6 \\
Qwen3-VL-8B-Instruct & Same & 25.0 & +28.4 \\
Qwen3-VL-32B-Thinking & Same & 47.4 & -9.8 \\
Gemini-3.1-Flash-Lite & Other & 41.7 & -1.1 \\
Gemini-3.1-Flash-Lite-Thinking & Other & 41.8 & -14.9 \\
Gemini-3.1-Pro & Other & 65.7 & -10.3 \\
GPT-5 & Other & 61.4 & -4.9 \\
GPT-5-mini & Other & 53.5 & -5.8 \\
Claude-4.5-Sonnet & Other & 44.2 & +2.8 \\
Claude-4.5-Haiku-Thinking & Other & 43.0 & -9.9 \\
Claude-4.5-Haiku & Other & 35.2 & -1.0 \\
\hline
\multicolumn{4}{l}{\textit{Gemini-3-Flash filter}} \\
Qwen3-VL-32B-Instruct & Other & 30.0 & -1.0 \\
Qwen3-VL-8B-Instruct & Other & 25.0 & -10.6 \\
Qwen3-VL-32B-Thinking & Other & 47.4 & +22.7 \\
Gemini-3.1-Flash-Lite & Same & 41.7 & +21.0 \\
Gemini-3.1-Flash-Lite-Thinking & Same & 41.8 & +40.9 \\
Gemini-3.1-Pro & Same & 65.7 & +40.4 \\
GPT-5 & Other & 61.4 & +24.8 \\
GPT-5-mini & Other & 53.5 & +22.2 \\
Claude-4.5-Sonnet & Other & 44.2 & +17.3 \\
Claude-4.5-Haiku-Thinking & Other & 43.0 & +20.7 \\
Claude-4.5-Haiku & Other & 35.2 & +15.8 \\
\hline
\multicolumn{4}{l}{\textit{GPT-5 mini filter}} \\
Qwen3-VL-32B-Instruct & Other & 30.0 & +1.0 \\
Qwen3-VL-8B-Instruct & Other & 25.0 & +0.9 \\
Qwen3-VL-32B-Thinking & Other & 47.4 & +24.3 \\
Gemini-3.1-Flash-Lite & Other & 41.7 & +19.2 \\
Gemini-3.1-Flash-Lite-Thinking & Other & 41.8 & +21.3 \\
Gemini-3.1-Pro & Other & 65.7 & +19.5 \\
GPT-5 & Same & 61.4 & +30.7 \\
GPT-5-mini & Same & 53.5 & +44.3 \\
Claude-4.5-Sonnet & Other & 44.2 & +15.8 \\
Claude-4.5-Haiku-Thinking & Other & 43.0 & +20.9 \\
Claude-4.5-Haiku & Other & 35.2 & +7.5 \\
\hline
\end{tabular}
\caption{Per-model overall accuracy and \(\Delta_{\mathrm{acc}}\). Overall
accuracy uses each model's valid responses in the full evaluation; the
difference uses the filter-specific common question set.}
\label{tab:filter-family-models}
\end{table*}

\section{Diversity of In-Situ Data}
\label{sec:data-diversity}

\begin{figure*}[t]
    \centering
    \includegraphics[width=\textwidth]{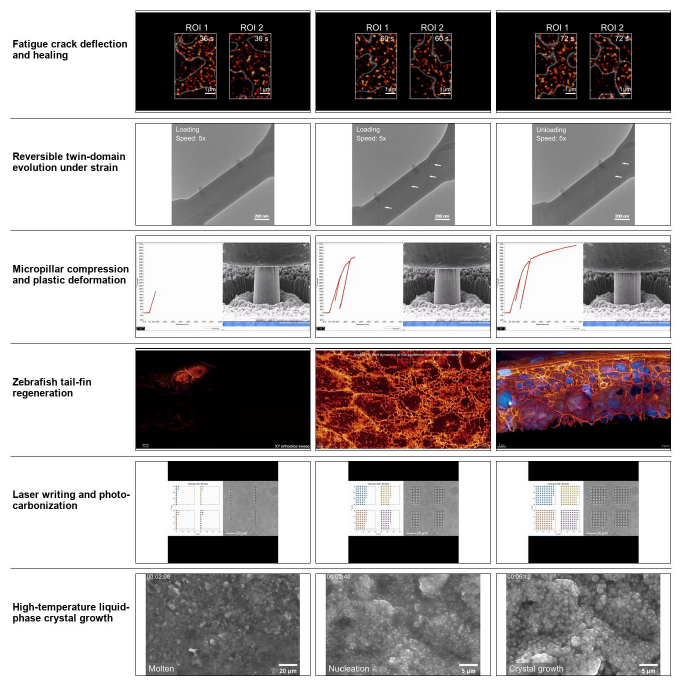}
    \caption{Representative examples of dynamic process categories.}
    \label{fig:dynamics-diversity}
\end{figure*}

\begin{figure*}[t]
    \centering
    \includegraphics[width=\textwidth]{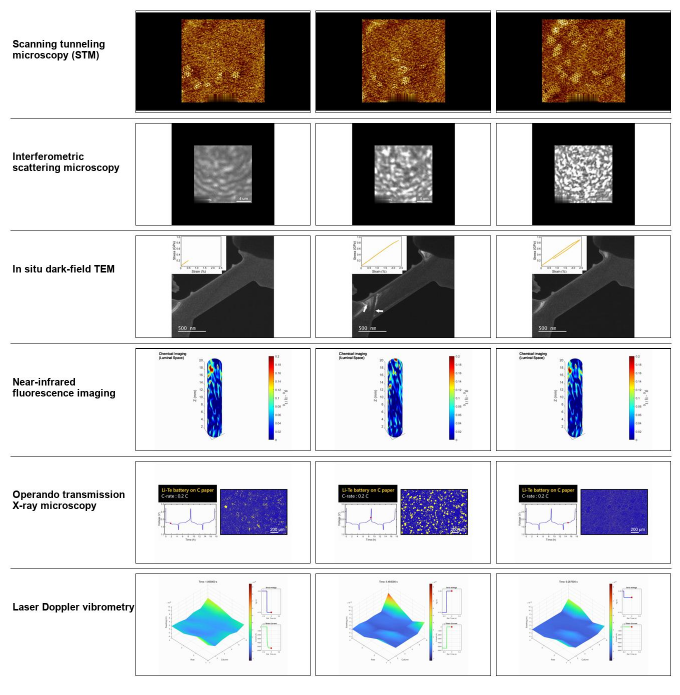}
    \caption{Representative examples of visual representation methods.}
    \label{fig:representation-diversity}
\end{figure*}

Our benchmark covers diverse scientific processes and visual representations. Figure~\ref{fig:dynamics-diversity} presents representative examples from six process categories, while Figure~\ref{fig:representation-diversity} shows examples of six representation methods. Together, these examples illustrate the range of processes and visual forms in the benchmark.

\section{Human Evaluation}
\label{sec:human-evaluation}

Three senior graduate students independently answered the same
evaluation subsets, consisting of 60 multi-frame questions and
30 video-clip questions. We report the mean accuracy across the
three evaluators, with 95\% confidence intervals estimated using
question-level bootstrap resampling.

\begin{table}[t]
\centering
\small
\setlength{\tabcolsep}{4pt}
\begin{tabular}{lrr}
\hline
\textbf{Setting} & \textbf{Mean Acc. (\%)} & \textbf{95\% CI} \\
\hline
Multi-frame (60) & 74.9 & [67.8, 80.6] \\
Video-clip (30) & 91.1 & [83.4, 95.4] \\
\hline
\end{tabular}
\caption{Human performance on the shared evaluation subsets,
averaged across three independent evaluators.}
\label{tab:human-evaluation}
\end{table}

\end{document}